\documentclass[letterpaper, 10 pt, conference]{ieeeconf}  

\IEEEoverridecommandlockouts                              

\usepackage{amsmath}
\usepackage{amssymb}
\usepackage{graphicx}
\usepackage{booktabs}
\usepackage{algorithm}
\usepackage{algpseudocode}
\usepackage{xcolor}
\usepackage[hidelinks]{hyperref}
\hypersetup{
  pdftitle={Fast and Intersection-free Simulation by Minimal-Coordinate Preconditioning for Articulated Manipulation},
  pdfauthor={Chun Yuan, Yunuo Chen, Fanlian Zeng, Yumeng He, Yuqi Meng, Chenfanfu Jiang, Yin Yang}
}

\title{\LARGE \bf
Fast and Intersection-free Simulation by Minimal-Coordinate Preconditioning
for Articulated Manipulation
}

\author{Chun Yuan$^{1}$, Yunuo Chen$^{2}$, Fanlian Zeng$^{3}$, Yumeng He$^{2}$,\\
Yuqi Meng$^{1}$, Chenfanfu Jiang$^{2}$, and Yin Yang$^{1}$\\[0.5ex]
{\small $^{1}$University of Utah \quad $^{2}$University of California, Los Angeles}\\
{\small $^{3}$Envora}}

\begin{document}

\maketitle
\thispagestyle{plain}
\pagestyle{plain}
\suppressfloats[t]

\begin{abstract}
Fast and reliable simulation remains challenging for contact-rich manipulation involving articulated mechanisms and thin geometric features, where penetration or tunneling can invalidate the motion. In rigid and articulated-body coordinates, rotational motion makes vertex trajectories nonlinear over a time step, requiring costly continuous collision detection along curved trajectories. Affine body dynamics (ABD) \cite{lan2022affine} instead linearly interpolates an affine map, making every vertex trajectory linear and allowing standard linear-trajectory tests to guarantee non-penetration. ABD pays for this advantage in its linear solve: its rigidity penalty makes Newton systems increasingly ill-conditioned, while twelve degrees of freedom per body make direct factorization expensive. We address both costs with a minimal-coordinate preconditioner. A closed-form split isolates the stiff deformation modes, while a null-space parameterization expresses the joint-feasible rigid block in minimal coordinates and reduces the remaining factorization to a small mechanism-level system.
We prove that the preconditioned spectrum tightens as rigidity increases, so convergence improves for stiffer bodies. We further show that the friction cone admits a quadratic majorizer that, when applied once per step, is absorbed into the system matrix, removing friction from the Newton loop and reducing iteration number by $85\%$ in the sticking regime. \textcolor{black}{Across contact-rich scenes with articulated mechanisms and thin geometry, the method requires one small Cholesky factorization and approximately two CG iterations per solve for the tested contact scenarios in near-rigid regime.}

\end{abstract}

\begin{figure}[t]
\centering
\includegraphics[width=\columnwidth]{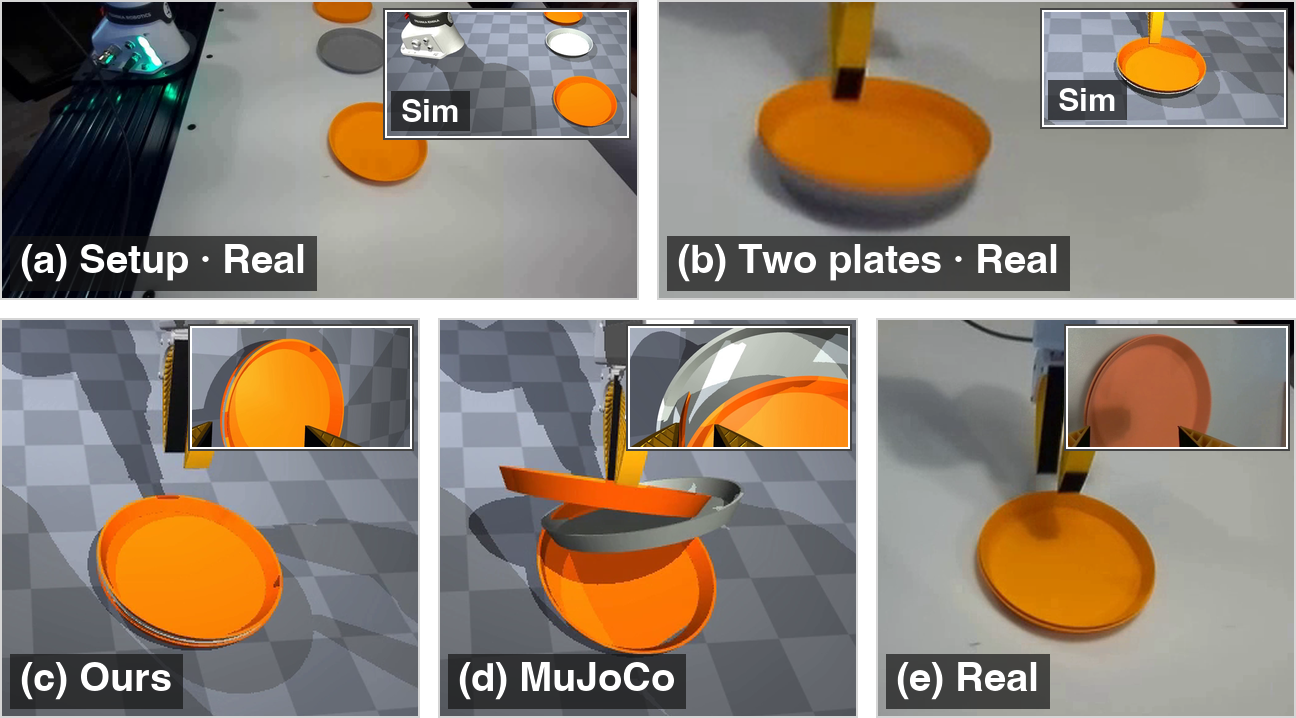}
\caption{\textcolor{black}{Plate stacking. Throughout the task, both simulators replay the same
Franka joint-position trajectory recorded during real execution.
(a) Real initial setup with a simulated view inset.
(b) Both simulators successfully stack two plates.
(c)--(e) Three-plate stacking results.
In this multi-contact task involving very thin, concave plates, the plates interpenetrate in MuJoCo,
whereas our method successfully reproduces the three-plate stack observed in the real execution.
Insets in (c)--(e) show wrist-camera views.}}
\label{fig:plate-stacking}
\end{figure}

\section{INTRODUCTION}
\label{sec:intro}

Contact-rich manipulation is central to robots operating in complex environments, where objects
frequently collide, slide, stick, and interact through articulated joints. Recent reconstruction
pipelines further produce sim-ready articulated assets at scale~\cite{he2026spark}, so simulators
increasingly face scenes dominated by jointed mechanisms and thin parts. Reliable simulation of
these interactions is essential for virtual teleoperation, large-scale reinforcement-learning
training, and pre-deployment policy validation. In these workflows, penetrations and missed
collisions can alter contact topology, produce physically impossible states, and corrupt the data
on which control policies depend. A practical simulator must therefore remain efficient and robust
under impacts, persistent friction, thin geometry, and tight clearances. In particular, it should
preserve non-intersection throughout each time step, rather than merely resolve penetrations after
they occur.

Incremental Potential Contact (IPC)~\cite{li2020incremental} addresses this requirement by combining
barrier-based contact potentials with continuous collision detection (CCD) to maintain
intersection-free trajectories. This framework has enabled intersection-free simulation of robotic
grasping and coupled rigid--deformable
manipulation~\cite{kim2022ipcgraspsim,chen2022midas,du2024intersection,fernandez2024stark,du2025embedded}.
For rigid and articulated bodies, rotational motion produces nonlinear vertex trajectories,
requiring costly curved-trajectory
CCD~\cite{redon2002fast,zhang2007continuous,ferguson2021intersection}.
Affine Body Dynamics (ABD)~\cite{lan2022affine}
avoids this geometric bottleneck by relaxing exact rigidity through a stiff orthogonality potential,
allowing linear vertex trajectories and efficient CCD while preserving IPC's non-intersection
guarantee. However, ABD pays for these benefits in the linear solve: twelve degrees of freedom per
body increase the factorization cost, while the large stiffness required to approximate rigidity
makes the Newton systems increasingly ill-conditioned. Joint constraints further couple body motions
in articulated systems~\cite{yang2024jade,chen2022unified}, while friction
curvature requires repeated Hessian evaluations within the Newton loop. Efficiently solving these
coupled systems is therefore a key bottleneck in contact-rich articulated simulation.

In this paper, we aim to retain ABD's efficient linear-trajectory CCD and non-intersection guarantee
while accelerating its computation. Specifically, we identify a subspace structure that enables faster
linear solves without altering ABD's affine formulation, and introduce a quadratic friction model to
reduce the cost of frictional nonlinearity. Our key observation is that orthogonality stiffness and
joint constraints act on complementary symmetric stretch and rigid-motion subspaces. Based on this
separation, we construct a minimal-coordinate preconditioner requiring factorization of only a small
symmetric positive-definite system, while the preconditioned spectrum tightens as rigidity increases.
We further reduce friction-related computation using a per-step quadratic majorizer that keeps the
friction Hessian fixed throughout the Newton loop.

In summary, we make two contributions:
\begin{itemize}
    \item A minimal-coordinate preconditioner for articulated ABD that reduces the factorization to a
    small SPD system, with a spectral analysis showing that the preconditioned spectrum tightens as
    rigidity increases.
    \item A per-time-step quadratic friction majorizer that removes friction-Hessian updates from the
    Newton loop.
\end{itemize}

\section{RELATED WORK}

\subsection{Intersection-Free Contact and Friction}

Rigid multibody contact is commonly modeled using complementarity-based time stepping or compliant
penalty forces~\cite{stewart1996implicit,todorov2012mujoco}. These formulations resolve contact at
discrete configurations, whereas preventing tunneling over a finite time step additionally requires
accounting for swept trajectories. Incremental Potential Contact (IPC) combines barrier energies
with continuous collision detection (CCD) to maintain intersection-free trajectories during
optimization~\cite{li2020incremental}. C-IPC extends this construction to mixed-dimensional solids,
shells, and rods with explicit thickness~\cite{li2021codimensional}, while Rigid-IPC formulates the
same guarantee directly in rigid-body coordinates~\cite{ferguson2021intersection}. Related barrier
formulations couple contact with articulated constraints~\cite{chen2022unified,yang2024jade} and
support robotic grasping and rigid--deformable
manipulation~\cite{kim2022ipcgraspsim,du2024intersection,fernandez2024stark,du2025embedded}.
Barrier-free constrained optimization has also been proposed for penetration-free elastodynamics
using CCD-generated active sets~\cite{zheng2026barrierfree}.

Friction in IPC is represented by a smooth dissipation potential whose magnitude is determined by a
lagged normal force~\cite{li2020incremental}. Separately, compliant frictional contact has been
formulated through convex optimization. SAP eliminates contact constraints to obtain an unconstrained
convex problem~\cite{castro2023sap}, while ICF generalizes this framework and introduces a Lagged
approximation that freezes the normal impulse in the tangential friction term while retaining an
implicit normal response~\cite{castro2025irrotational}. Our construction uses the same lagged-normal
structure together with IPC barrier contact, but majorizes the smooth friction potential once per
time step so that its Hessian remains fixed throughout the Newton loop.

\subsection{Affine and Articulated Body Dynamics}

Minimal rigid-body coordinates use six velocity degrees of freedom per body, but rotational motion
generates curved vertex trajectories and consequently more expensive guaranteed
CCD~\cite{redon2002fast,zhang2007continuous,ferguson2021intersection}. Affine Body Dynamics
(ABD) instead represents each body by a 12-DOF affine map, embeds its detailed collision geometry
through this map, and enforces near-rigidity through a stiff orthogonality
potential~\cite{lan2022affine}. The resulting linear vertex trajectories enable standard linear CCD,
at the cost of a larger and increasingly ill-conditioned Newton system. Embedded IPC extends the
same use of embedded collision geometry from affine bodies to reduced elastic simulation while
retaining IPC-based non-intersection~\cite{du2025embedded}.
For affine bodies, StiffGIPC accelerates GPU IPC through hash-based Hessian reduction
and uses a per-body $12\times12$ block-diagonal preconditioner~\cite{huang2025stiffgipc}.

Recent work introduces Multi-Affine-Body Dynamics (M-ABD), which extends ABD to articulated systems
using reusable co-rotated per-body factorizations and a constraint-dual KKT
solve~\cite{he2026mabd}. For a floating-base tree of one-DOF hinge or prismatic joints, M-ABD's
reduced solve contains five dual variables per joint. M-ABD treats contact and motor
couplings explicitly to preserve reusable per-body factorizations. By contrast, our factorized rigid
block adds only one motion variable per joint beyond the six floating-base variables, while the
matrix-free Newton operator retains both couplings.

\subsection{Minimal Coordinates and Preconditioning}

Minimal-coordinate articulated-body algorithms exploit kinematic tree structure to apply or invert
mechanism inertia efficiently~\cite{walker1982efficient,featherstone2008rigid}. Constraint-based
formulations instead retain per-body coordinates and enforce joints through KKT, Schur-complement,
or null-space constructions. Our preconditioner combines these views: it retains ABD's stretch modes
while representing joint-feasible rigid motion in minimal coordinates. Unlike the
per-body block-diagonal preconditioner used for affine bodies in
StiffGIPC~\cite{huang2025stiffgipc}, our subspace split treats the dominant rigidity stiffness
directly while retaining contact, friction, and motor couplings in the matrix-free Newton operator.

\section{METHOD}

\subsection{Preliminaries}

\textit{Affine bodies.} ABD \cite{lan2022affine} gives each body $b$ twelve degrees of freedom, a
matrix $A_b \in \mathbb{R}^{3 \times 3}$ and a translation $t_b \in \mathbb{R}^3$, so that a material
point $X$ maps to $x = A_b X + t_b$. Because this map is affine, a vertex moves along a straight
line whenever $(A_b, t_b)$ is interpolated linearly over a step, which is what reduces continuous
collision detection to the linear case. We collect the velocities of all $n_b$ bodies into
$v = (\mathrm{vec}\,\dot A_b,\ \dot t_b)_b \in \mathbb{R}^{12 n_b}$ and write $h$ for the time step.

\textit{Rigidity and $\beta$.} A body is held near-rigid by penalizing its distance to the nearest
rotation,
\begin{equation}
V_{\mathrm{orth}}(A_b) = \tfrac{k}{2} \min_{R \in SO(3)} \lVert A_b - R \rVert_F^2 ,
\end{equation}
whose minimizer is the polar factor $R_b = \mathrm{polar}(A_b)$. This is an equivalent near-rigid
penalty to the orthogonality energy of \cite{lan2022affine}, differing only in how deviation from
$SO(3)$ is measured; we use the polar form because it linearizes directly to the projector below.
Writing $A_b = R_b S_b$ for the
polar decomposition gives $V_{\mathrm{orth}} = \tfrac{k}{2} \lVert S_b - I \rVert_F^2$: the
potential sees only the stretch and is blind to the rotation. Perturbing about a rigid
configuration by $\delta\!A$ gives $S_b - I = \mathrm{sym}(R_b^\top \delta\!A) + O(\delta\!A^2)$,
so
\begin{equation}
\nabla^2 V_{\mathrm{orth}} = k \, P_{\mathrm{sym}} , \qquad
P_{\mathrm{sym}} : \delta\!A \mapsto R_b \, \mathrm{sym}(R_b^\top \delta\!A) ,
\label{eq:psym}
\end{equation}
an orthogonal projector of rank six per body that annihilates the translations. At velocity level
this contributes $2\beta P_{\mathrm{sym}}$ with $\beta = h^2 k / 2$. Rigidity and conditioning are
thus governed by the same parameter: $\beta$ cannot be lowered without making the bodies softer, so
every rigid scene is ill-conditioned.

\textit{Normal contact.} Bodies interact through the IPC barrier \cite{li2020incremental}
\begin{equation}
\ell_n(d) = -(d - \hat d)^2 \log (d / \hat d) , \qquad 0 < d \leq \hat d ,
\end{equation}
zero beyond $\hat d$, with each Newton step clamped by a continuous collision detection query so
that every iterate stays feasible.

\textit{Friction.} Friction is modelled by the smoothed elliptic potential
\begin{equation}
\ell_t(v_t) = \gamma_{n0} \big( s(v_t) - \varepsilon_s \big) , \quad
s(v_t) = \sqrt{\mu^2 \lVert v_t \rVert^2 + \varepsilon_s^2} ,
\label{eq:friction}
\end{equation}
with $v_t$ the tangential relative velocity, $\mu$ the friction coefficient and $\varepsilon_s$ a
stiction regularizer. The coefficient $\gamma_{n0}$ is just the normal impulse of the previous step,
the gradient of $\ell_n$ evaluated at $q_0$. Lagging it one step is what makes $\ell_t$
convex in $v_t$ \cite{castro2025irrotational}, with gradient $\nabla \ell_t = a(v_t) \, v_t$,
$a = \gamma_{n0} \mu^2 / s$. Friction therefore couples to normal contact only through this scalar.

\textit{Joints.} We support two one-degree-of-freedom joints. Both are specified in the bodies'
material frames and carried by the polar factors $R_b(A_b)$ in \eqref{eq:psym} rather than by $A_b$
itself. A hinge, with anchor $p_b$ and axis $u_b$ in each body, is assembled and aligned when
\begin{equation}
\begin{aligned}
c_p &= \big( R_0(A_0) \, p_0 + t_0 \big) - \big( R_1(A_1) \, p_1 + t_1 \big) = 0 , \\
c_u &= R_0(A_0) \, u_0 - R_1(A_1) \, u_1 = 0 .
\end{aligned}
\label{eq:hinge}
\end{equation}
A prismatic joint, with $u$ and $v$ spanning the plane normal to its axis in body $0$, holds when
\begin{equation}
\begin{bmatrix} (R_0 u)^\top (t_1 - t_0) \\ (R_0 v)^\top (t_1 - t_0) \end{bmatrix} = 0 ,
\qquad
R_0 = R_1 .
\label{eq:prismatic}
\end{equation}
Either way five of the six relative rigid degrees of freedom are removed, leaving one. A joint can
also carry a small spring on its own coordinate, of stiffness $k_\theta$, contributing
$h^2 k_\theta$ to the Hessian.

\textit{The step problem.} The joint conditions \eqref{eq:hinge}--\eqref{eq:prismatic} are
configuration-level and reach
the step unknown only through $q = q_0 + h v$. We do not impose them directly, but linearize about
$q_0$, so that they act on the step as $h G v = -c(q_0)$, with $G = \partial c / \partial q$ the
constraint Jacobian and $c$ stacking the residuals of the scene's $n_j$ joints. The right-hand side
is the gap the step must close. Both are re-formed at every step, so whatever one linearization leaves behind
becomes the next step's gap. An implicit step then solves
\begin{equation}
\min_{v} \ \tfrac{1}{2} \lVert v - v^* \rVert_M^2 + \ell(v)
\quad \text{s.t.} \quad h G v = -c(q_0) ,
\label{eq:step}
\end{equation}
where $v^*$ is the free-motion velocity, $M$ the mass matrix, and $\ell$ collects the orthogonality,
barrier, friction and joint-spring potentials evaluated at $q = q_0 + h v$. Differentiating twice
through that relation is what places $h^2$ in $\beta$.

Newton's method solves \eqref{eq:step} by iterating on $v$. The Hessian of its objective is
\begin{equation}
H = 2\beta P_{\mathrm{sym}} + H_{\mathrm{f}} , \qquad
H_{\mathrm{f}} = M + J^\top K J ,
\label{eq:hessian}
\end{equation}
with $H_{\mathrm{f}}$ the $\beta$-free part. Here
$J = \partial x / \partial q$ maps the generalized coordinates to the surface vertex positions on
which the contact and friction potentials are defined, and $K$ is the Hessian of those potentials
with respect to $x$; since $x = A_b X + t_b$ is linear in $q$, $J$ depends only on the material
coordinates and is constant over the step.

Both costs identified in Section~\ref{sec:intro} are visible in \eqref{eq:hessian}: the
$2\beta P_{\mathrm{sym}}$ term is what makes $H$ ill-conditioned, and the $12 n_b$ dimension of $H$
is what makes a direct solve expensive.

\subsection{The Orthogonal Split and Minimal Coordinates}
\label{sec:split}

The projector $P_{\mathrm{sym}}$ in \eqref{eq:psym} has rank $6 n_b$ and annihilates the
translations, so it splits the velocity space into two halves of equal dimension. Write
\begin{equation}
v = Q_s s + Q_a r ,
\label{eq:split}
\end{equation}
where $s, r \in \mathbb{R}^{6 n_b}$ stack per-body blocks: $s_b \in \mathbb{R}^6$ is the stretch
rate of body $b$, carried by $Q_s$ into the symmetric part of $\dot A_b$ in the frame $R_b$, and
$(\omega_b, \dot t_b) \in \mathbb{R}^6$ is its angular and linear rigid velocity, carried by $Q_a$
into the antisymmetric part and the translation. Both are normalized to be isometries, and their
ranges are orthogonal complements,
\begin{equation}
Q_s^\top Q_s = Q_a^\top Q_a = I , \quad
Q_s^\top Q_a = 0 , \quad
Q_s Q_s^\top + Q_a Q_a^\top = I ,
\label{eq:identities}
\end{equation}
with $P_{\mathrm{sym}} Q_s = Q_s$ and $P_{\mathrm{sym}} Q_a = 0$: the stretch block is the range of
$P_{\mathrm{sym}}$ and the rigid block is its kernel. The translations belong to $Q_a$ because
$P_{\mathrm{sym}}$ is zero on their rows, so they carry no $\beta$.

In the orthonormal basis $Q = [\,Q_s \ \ Q_a\,]$ the Hessian therefore has blocks
$Q_s^\top H Q_s = 2\beta I + \bar H_{ss}$, $Q_s^\top H Q_a = H_{sa}$ and
$Q_a^\top H Q_a = H_{aa}$, where $\bar H_{ss} = Q_s^\top H_{\mathrm{f}} Q_s$ and likewise for the
other two, all $O(1)$ and free of $\beta$. The entire $\beta$-dependence of the scene Hessian is the
single term $2\beta I$ on the stretch block. This is an exact change of coordinates, not an
approximation; what it buys is a stiffness that is a scalar on one block and absent from the other,
which Section~\ref{sec:precond} turns into a preconditioner.

\textit{Joints see only the rigid block.} The joint conditions depend on $A_b$ only
through $R_b(A_b)$, and to first order a perturbation of $A_b$ moves $R_b$ through its antisymmetric
part alone, its symmetric part changing $S_b$ instead. So $G$ annihilates the stretch directions,
$G Q_s = 0$, and writing $\bar G := G Q_a$ the step problem \eqref{eq:step} reads
\begin{equation}
\begin{aligned}
\min_{s, r} \ \ & \tfrac{1}{2} \lVert Q_s s + Q_a r - v^* \rVert_M^2 + \ell(Q_s s + Q_a r) \\
\text{s.t.} \ \ & h \bar G r = -c(q_0) .
\end{aligned}
\label{eq:stepsr}
\end{equation}
The objective couples the two blocks, but $s$ does not appear in the constraint at all. This is
what carrying the joint frame on $R_b$ buys: taken on $A_b$ instead, the residuals would depend on
the stretch too, $G Q_s \neq 0$, and the constraint would tie the blocks together.

\textit{Minimal coordinates.} Because the constraint is affine in $r$, its solution set
can be written down directly. With
\begin{equation}
r = r_p + Z \theta , \quad
Z = \ker \bar G , \quad
r_p = -\tfrac{1}{h} \bar G^{+} c(q_0) ,
\label{eq:nullspace}
\end{equation}
the columns of $Z$ span the homogeneous joint-feasible rigid velocities, and $\theta$ contains only
their independent coordinates. Every $r$ constructed by \eqref{eq:nullspace} therefore satisfies
the linearized joint conditions exactly, so no multiplier appears in the solve. Here $\bar G^{+}$
is the pseudo-inverse: each joint removes
five degrees of freedom, so
$\mathrm{rank}\,\bar G = 5 n_j$, which is fewer than the number of rows whenever a joint is encoded
redundantly, as the hinge is above.
For a tree of $n_b = n_j + 1$ bodies,
\begin{equation}
\dim Z = 6 n_b - 5 n_j = 6 + n_j ,
\label{eq:mechdim}
\end{equation}
six floating-base degrees of freedom and one per joint. Thus $\theta$ provides a minimal set of
velocity coordinates for the linearized rigid mechanism. Both $Z$ and $Z^\top$ are applied implicitly
through standard kinematic tree recursions~\cite{featherstone2008rigid}, without explicitly
assembling $Z$ (Section~\ref{sec:impl}).
Substituting \eqref{eq:nullspace} into
\eqref{eq:stepsr} removes the constraint altogether,
\begin{equation}
\min_{s, \theta} \ \tfrac{1}{2} \lVert v - v^* \rVert_M^2 + \ell(v) ,
\qquad
v = Q_s s + Q_a ( r_p + Z \theta ) ,
\label{eq:stheta}
\end{equation}
an unconstrained problem in $6 n_b + 6 + n_j$ unknowns. Here ``minimal'' applies to the rigid
mechanism block $\theta$: it has been reduced exactly from $6 n_b$ to $6 + n_j$, while the ABD
stretch block $s$ is intentionally retained. Because $c(q_0)$ is
re-measured at every step, what one linearization leaves behind is closed by the next rather than
accumulating.

\subsection{Spectral Clustering of the Preconditioner}
\label{sec:precond}

In the coordinates of \eqref{eq:stheta} the Hessian and our preconditioner are
\begin{equation}
\hat H =
\begin{bmatrix} 2\beta I + \bar H_{ss} & H_{s\theta} \\ H_{s\theta}^\top & H_{\theta\theta} \end{bmatrix} ,
\qquad
\hat B =
\begin{bmatrix} 2\beta I & 0 \\ 0 & H_{\theta\theta} \end{bmatrix} ,
\label{eq:precond}
\end{equation}
with $H_{\theta\theta} = Z^\top H_{aa} Z$ and $H_{s\theta} = H_{sa} Z$. Only $H_{\theta\theta}$ is
ever factorized, at dimension $6 + n_j$; the stretch block is a multiple of the identity and
inverts for free. This is where the reduction pays: one Cholesky of size $6 + n_j$ in place of a
direct solve of size $12 n_b$.

Writing $\hat B^{-1} \hat H = I + E$,
\begin{equation}
E = \begin{bmatrix} D & X \\ Y & 0 \end{bmatrix} ,
\quad
D = \frac{\bar H_{ss}}{2\beta} , \ \
X = \frac{H_{s\theta}}{2\beta} , \ \
Y = H_{\theta\theta}^{-1} H_{s\theta}^\top .
\label{eq:E}
\end{equation}
With $\mu = \lambda - 1$, an eigenvector $(u, w)$ of $E$ obeys
\begin{equation}
E \begin{bmatrix} u \\ w \end{bmatrix} = \mu \begin{bmatrix} u \\ w \end{bmatrix}
\ \Longrightarrow \
\mu^2 u = \mu \, D u + X Y u .
\label{eq:mu}
\end{equation}
Here $X Y = H_{s\theta} H_{\theta\theta}^{-1} H_{s\theta}^\top / 2\beta$ is symmetric positive
semidefinite, so the Rayleigh quotient of \eqref{eq:mu} with $u$ gives
$\mu^2 \leq |\mu| \, \delta + \eta^2$, with $\delta = \lVert \bar H_{ss} \rVert / 2\beta$ and
$\eta^2 = \lambda_{\max}(X Y)$. Solving the quadratic, every eigenvalue of $\hat B^{-1} \hat H$
satisfies
\begin{equation}
| \lambda - 1 | \ \leq \ \varepsilon := \frac{\delta}{2} + \sqrt{\frac{\delta^2}{4} + \eta^2} .
\label{eq:cluster}
\end{equation}
Both $\delta$ and $\eta^2$ are $O(\beta^{-1})$, so $\varepsilon = O(\beta^{-1/2})$: the
preconditioner does not merely survive stiffening, it improves under it.

Preconditioned conjugate gradients (PCG) with the polynomial
$p_m(\lambda) = (1 - \lambda)^m$ then gives
\begin{equation}
\lVert e_m \rVert_{\hat H} \, / \, \lVert e_0 \rVert_{\hat H} \ \leq \ \varepsilon^m .
\label{eq:cgrate}
\end{equation}
One caveat is worth stating plainly: $\bar H_{ss}$ and $H_{s\theta}$ contain the barrier Hessian, so
$\varepsilon$ is set by the ratio of contact stiffness to $\beta$, and the $O(\beta^{-1/2})$ rate is
the behaviour at fixed barrier parameters rather than an unconditional statement about $\beta$.

\subsection{Quadratization of the Friction Potential}
\label{sec:friction}

\begin{figure}[t]
\centering
\includegraphics[width=\columnwidth]{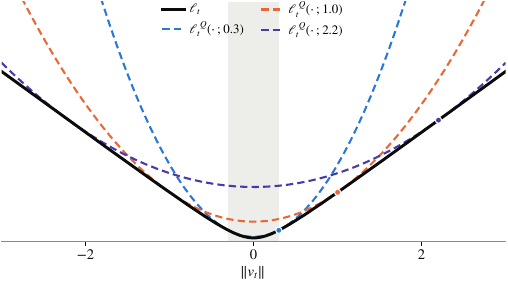}
\caption{The smoothed friction cone $\ell_t$, and the quadratic surrogate $\ell_t^{\,Q}$ built about
three different velocities. Every step rebuilds the surrogate about that step's tangential
velocity, where it touches the cone; everywhere else it lies above. The shaded band is the stiction region
$\lVert v_t \rVert \leq \varepsilon_s / \mu$, where the cone is smoothed and the surrogate is
stiffest.}
\label{fig:majorizer}
\end{figure}

A cone carries no curvature along its rays, so Newton gains little from the exact friction Hessian.
We therefore replace the cone, at each step, by a quadratic surrogate.

Read \eqref{eq:friction} as a function of $u = \lVert v_t \rVert^2$ rather than of $v_t$. It is then
$\gamma_{n0} ( \sqrt{\mu^2 u + \varepsilon_s^2} - \varepsilon_s )$, a square root of an affine
function of $u$, hence \emph{concave} in $u$. The tangent to a concave function lies above it
everywhere, so linearizing in $u$ at any $v_t^0$ yields a global upper bound, quadratic in
$v_t$:
\begin{equation}
\ell_t(v_t) \ \leq \ \ell_t^{\,Q}(v_t ; v_t^0) = \tfrac{1}{2} a_0 \lVert v_t \rVert^2 + c ,
\label{eq:major}
\end{equation}
with curvature $a_0 = \gamma_{n0} \mu^2 / s(v_t^0)$ and $c$ fixed so that the two agree at $v_t^0$. The bound is tight there in gradient as well,
since $\nabla \ell_t^{\,Q} = a_0 v_t^0 = \nabla \ell_t(v_t^0)$ at $v_t = v_t^0$;
Fig.~\ref{fig:majorizer} shows the construction for three of them. Note that $a_0$ is exactly the isotropic bound on $\nabla^2 \ell_t$, so the majorizer is
not a loose envelope but the tightest quadratic of its form.

We expand about the velocity of the previous step and take a single majorization step. Since
$\ell_t^{\,Q}$ is quadratic in $v_t$, and $v_t = J_t v$ for a tangential Jacobian $J_t$ that the lag
holds fixed, both its gradient and its Hessian are carried by one constant matrix,
\begin{equation}
H \ \leftarrow \ H + J_t^\top \mathrm{diag}(a_0) J_t ,
\label{eq:absorb}
\end{equation}
formed once per step and unchanged across Newton iterations. It is positive semidefinite by
construction, since $a_0 > 0$, so it needs no eigenvalue projection.

The construction is first-order consistent. As $h \to 0$, $\ell_t^{\,Q}(\cdot \, ; v_t^0)$ converges
to $\ell_t$ at rate $O(h)$, since it is expanded about the previous step's velocity and velocities
move by $O(h)$ per step. And $\ell_t$ is itself a consistent first-order approximation of the compliant model with
regularized friction that it is built from \cite{castro2025irrotational}. The quadratic model therefore
inherits that order.

\subsection{Implementation}
\label{sec:impl}

\begin{algorithm}[t]
\caption{One time step}
\label{alg:step}
\begin{algorithmic}[1]
\State on the contact set at $q_0$: \ $\gamma_{n0}$, \ $a_0$, \ $J_t$
\Comment{friction}
\State form $G$, $c(q_0)$; \ $Z \gets \ker \bar G$; \ $r_p \gets -\tfrac{1}{h} \bar G^{+} c(q_0)$
\State $(s, \theta) \gets$ coordinates of $v_0$
\Repeat
  \State $v \gets Q_s s + Q_a (r_p + Z \theta)$
  \State contact set at $q_0 + h v$; assemble $\nabla E$
\Comment{barrier}
  \State assemble $H_{\theta\theta} = Z^\top H_{aa} Z$ and factorize it
  \State solve $\hat H \Delta = -\nabla E$ by PCG with $\hat B$, matrix-free,
  \Statex \hskip\algorithmicindent exiting on $g^\top \hat B^{-1} g$
  \State $\alpha \gets$ CCD time of impact, then backtracking
  \State $(s, \theta) \gets (s, \theta) + \alpha \Delta$
\Until{$\lVert \nabla E \rVert_\infty < 10^{-4}$}
\State $q \gets q_0 + h v$
\end{algorithmic}
\end{algorithm}

Algorithm~\ref{alg:step} is the step in full. The two contact sets differ, and deliberately so.
Friction is built on the set at $q_0$ and then left alone for the rest of the step, which is what
lagging $\gamma_{n0}$ means~\cite{castro2025irrotational} and what fixes $J_t$, and the joint data $G$, $Z$ and $r_p$ of
\eqref{eq:nullspace} are formed once in the same way. The barrier is the exception: it uses the
current set, re-determined at every iterate as in \cite{li2020incremental}. The iteration itself runs
in the split coordinates $(s, \theta)$, with $\theta$ minimal for the rigid mechanism and $v$
recovered whenever it is needed.

\textit{Nothing large is ever formed.} Neither $\hat H$ nor $Z$ is assembled. The implicit map $Z$
is represented by the tree topology and the joint axes and anchors at $q_0$: each joint coordinate
affects only bodies in its descendant subtree. A product with $\hat H$ is a sequence of applications
of $J$, $K$, $Q_s$, $Q_a$ and $Z$, and both $Z$ and $Z^\top$ are applied through tree recursions:
prolongation $Z\theta$ sweeps root to leaves, accumulating each joint's contribution onto the bodies
below it, and restriction $Z^\top f$ sweeps leaves to root, accumulating subtree wrenches and
projecting them onto the joint motion directions. The conjugate gradient iteration is
therefore matrix-free throughout. The one object that is formed and factorized is the mechanism
block $H_{\theta\theta}$, of dimension $6 + n_j$; its mass part is the composite rigid-body inertia
of the mechanism, so it can be assembled by the standard composite rigid-body recursion
\cite{walker1982efficient, featherstone2008rigid}.

\textit{Exiting the linear solve.} The conjugate gradient iteration exits on
$g^\top \hat B^{-1} g$, with $g$ the residual of the linear system. This estimates $g^\top \hat H^{-1} g = \lVert e \rVert_{\hat H}^2$,
the error of the linear solve in the norm conjugate gradients minimizes, and \eqref{eq:cluster}
bounds the estimate,
\begin{equation}
1 - \varepsilon \ \leq \
\frac{g^\top \hat B^{-1} g}{g^\top \hat H^{-1} g} \ \leq \ 1 + \varepsilon .
\label{eq:gapbound}
\end{equation}
It also carries units of energy, those of the objective in \eqref{eq:step} itself, so a fixed
threshold means the same thing from scene to scene and sits on the same scale as the decrease the
backtracking line search accepts.

\begin{figure*}[t]
\centering
\includegraphics[width=0.96\textwidth]{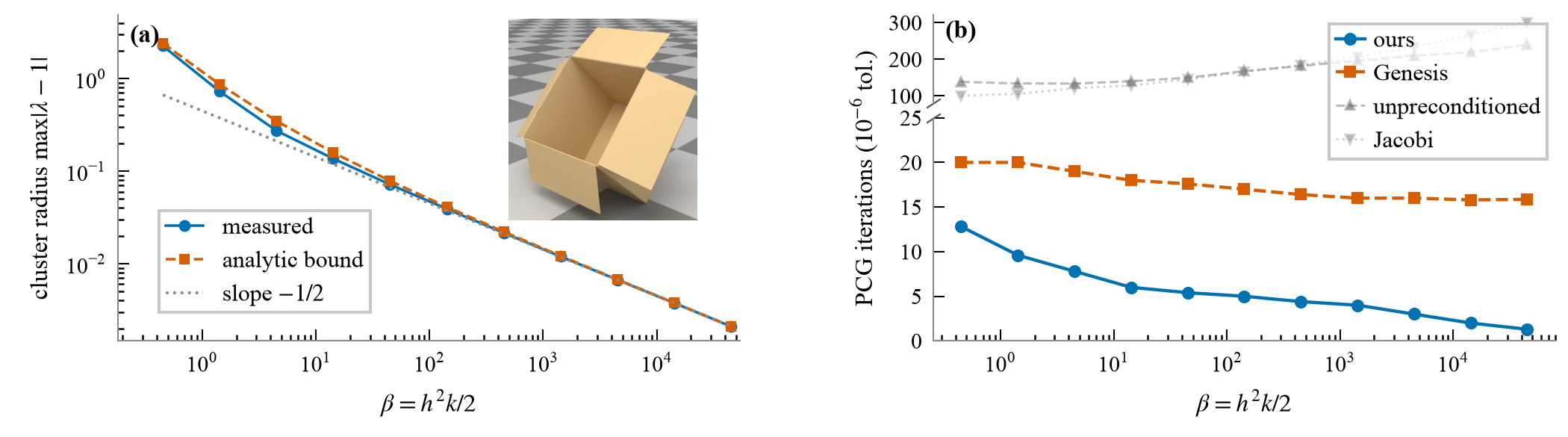}
\caption{Effect of affine stiffness in the cardboard-box scene. (a) The measured cluster
radius $\max |\lambda-1|$ remains below the analytic bound in Eq.~\eqref{eq:cluster} and approaches the predicted
$O(\beta^{-1/2})$ regime at high stiffness. (b) PCG iterations for our method,
Genesis's ABD block-Jacobi baseline, and two internal preconditioner baselines, all solved to a
tolerance of $10^{-6}$. The Genesis baseline uses penalty joints and a per-body $12\times12$
block-diagonal preconditioner.}
\label{fig:stiffness}
\end{figure*}

\begin{figure*}[t]
\centering
\includegraphics[width=0.48\textwidth]{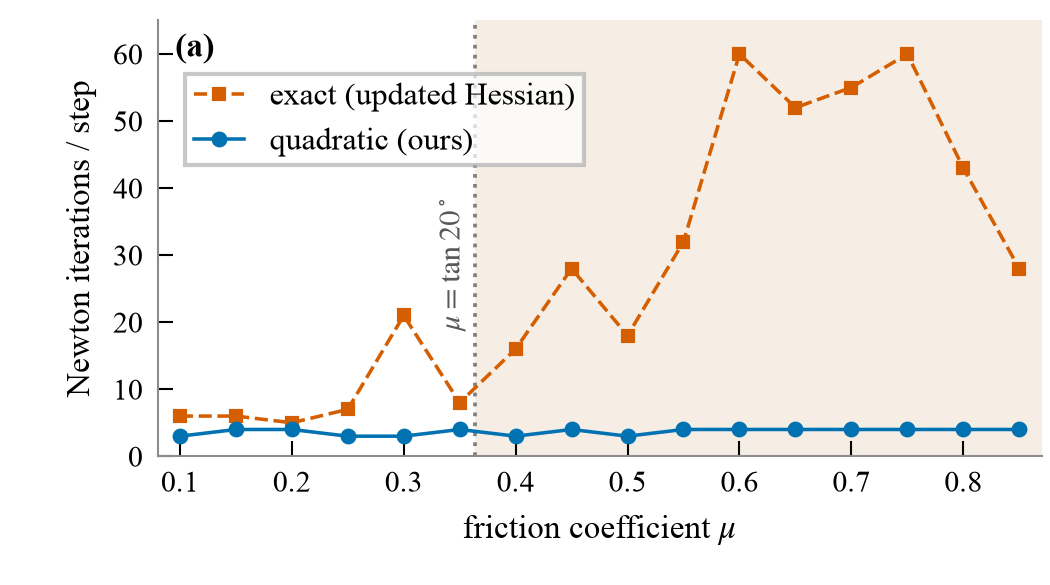}\hfill
\includegraphics[width=0.48\textwidth]{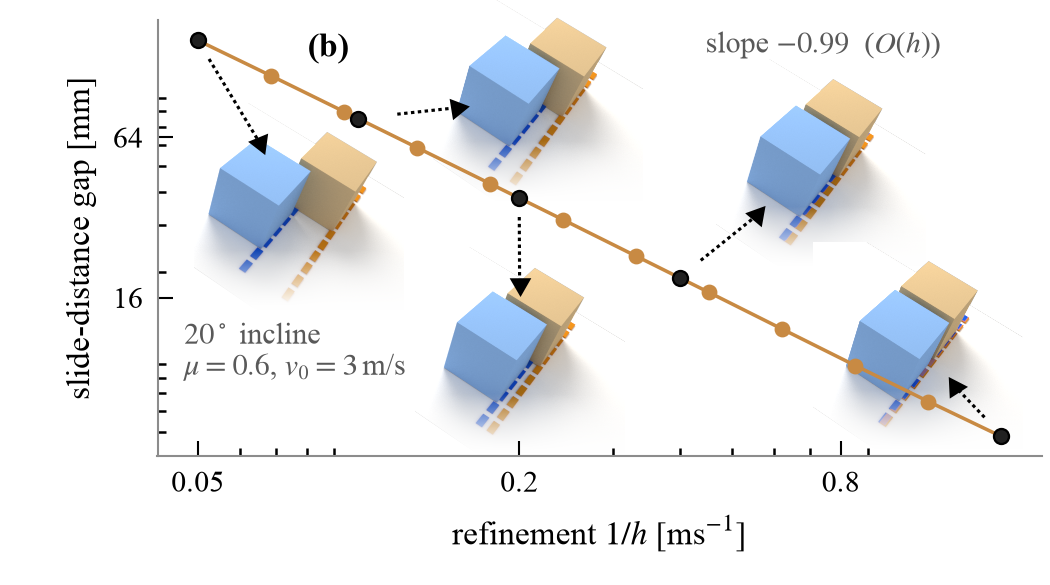}
\caption{Effect of friction quadratization. (a) Newton iterations per step on a $20^\circ$ incline;
the shaded region begins at the sticking threshold $\mu=\tan 20^\circ$. (b) Slide-distance gap
between the quadratic surrogate and the exact friction model under time-step refinement. Insets
show the final rest poses side by side (yellow: ours; blue: exact), with dashed lines marking their
downhill stopping positions.}
\label{fig:friction}
\end{figure*}

\section{EXPERIMENTS}

The evaluation proceeds at three levels: the linear solver, the friction model, and the complete
simulator. The stiffness and friction studies examine the two algorithmic contributions, while the
throughput and manipulation experiments evaluate their combined performance in batched and
contact-rich settings. All experiments were run on a workstation equipped with a 24-core Intel
Core Ultra 9 285K CPU and an NVIDIA GeForce RTX 5090 GPU.

\subsection{Stiffness Sweep}

The stiffness sweep tests the prediction that increasing affine stiffness tightens the eigenvalue
cluster and reduces PCG iterations for our preconditioner. The scene is a cardboard box with four
hinges. We use a fixed frame during impact with the ground for the stiffness sweep.
With $h=3\,\mathrm{ms}$, the affine stiffness spans $k=10^5$--$10^{10}$, corresponding to
$\beta=h^2k/2$ from $0.45$ to $4.5\times10^4$. The spectral probes and PCG solves use double
precision. For this comparison, all PCG solves use an absolute residual tolerance of $10^{-6}$.

We compare the linear-solver performance of our method with commonly used preconditioning
approaches for ABD. All methods use PCG. The comparison includes our
reduced-system preconditioner and three full-space baselines: the per-body block-Jacobi
preconditioner used by Genesis's ABD implementation~\cite{huang2025stiffgipc}, the identity
($P=I$), and diagonal Jacobi. The baselines define their preconditioners on the full $12n_b$ ABD
system without explicit joint rows, whereas ours is built on the feasible reduced system.
The Genesis baseline imposes joints through penalties and inverts each body's
$12\times12$ diagonal Hessian block; the other two use the identity and the scalar Hessian diagonal,
respectively.

Fig.~\ref{fig:stiffness}(a) verifies both parts of the spectral claim. Across all stiffness values,
the measured cluster radius remains below the analytic bound in Eq.~\eqref{eq:cluster}. Over the
final decade, $\beta=4.5\times10^3$--$4.5\times10^4$, a log--log fit gives a
slope of $-0.504$, matching the predicted $-1/2$ asymptote. Across the full sweep, the cluster
radius falls by three orders of magnitude, from $2.25$ to $2.10\times10^{-3}$.

The improved spectrum translates directly to linear-solve cost in Fig.~\ref{fig:stiffness}(b). Our
mean PCG count decreases from 12.8 to 1.3 iterations over the sweep.
At $\beta=4.5\times10^4$, Genesis's block-Jacobi preconditioner, unpreconditioned CG,
and Jacobi require 15.9, 239.4, and 301.5 iterations, respectively. Genesis's block-Jacobi
preconditioner remains nearly level between 15.8 and 20.0 iterations, while the unpreconditioned and
Jacobi counts grow with stiffness. Thus
only our preconditioner yields a monotone decrease in PCG iterations as the affine stiffness
increases, consistent with the error bound in Eq.~\eqref{eq:cgrate}.

\begin{figure*}[t]
\centering
\includegraphics[width=0.96\textwidth]{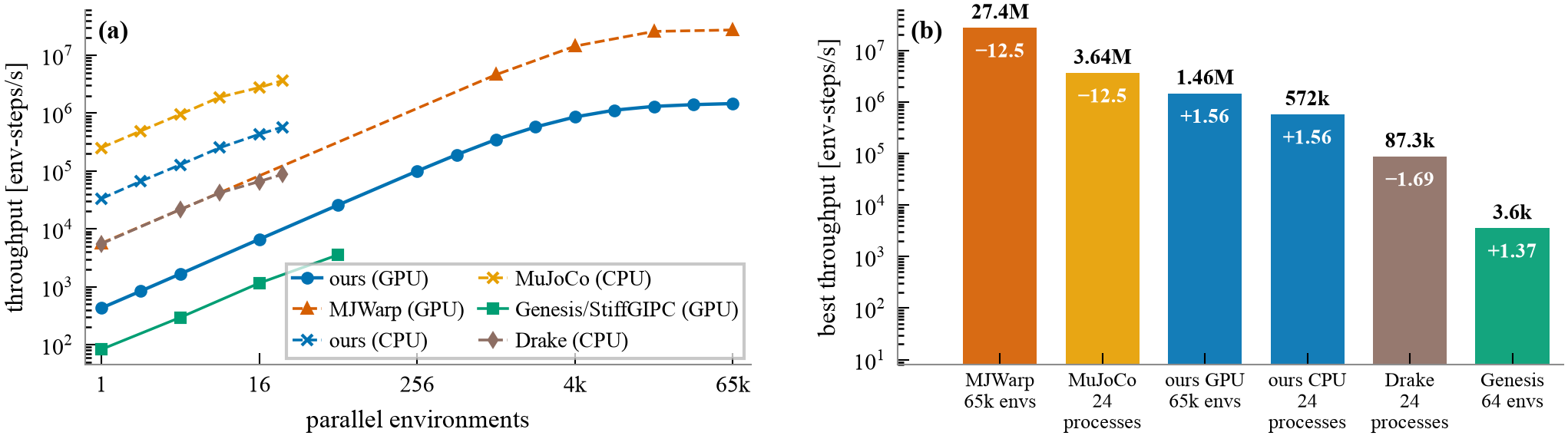}
\caption{Throughput and contact fidelity on the four-hinge cardboard box, using the same simple
mesh for every method. (a) Scaling with the number of parallel environments. GPU methods batch
worlds, whereas CPU methods use 1--24 single-thread processes. (b) Best measured throughput for each
implementation; labels state the measured batch size or process count, and values inside the bars
are minimum signed distances in millimeters, with negative values indicating penetration.}
\label{fig:throughput}
\end{figure*}

\begin{figure*}[t]
\centering
\includegraphics[width=\textwidth]{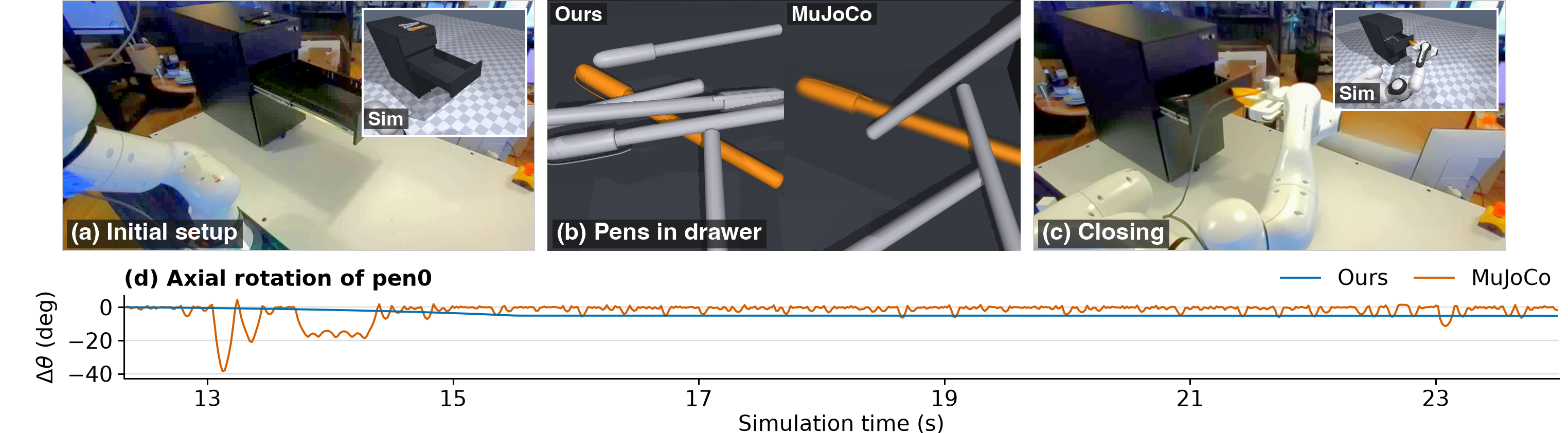}
\caption{\textcolor{black}{Sweeping pens into a cabinet. (a) Real initial setup and (c) drawer
closing, with corresponding simulated views inset. Both simulators complete the task.
(b) Six overlaid frames of the tracked orange pen: jitter in MuJoCo produces visible ghosting,
while the pen remains stable in ours. (d) Quantification of rotational jitter using the tracked
pen's angular displacement about its long axis, measured relative to its initial orientation
in the displayed interval for each simulator.}}
\label{fig:sweeping-pens}
\end{figure*}

\subsection{Friction}

Having established the stiffness scaling, the next study turns to friction quadratization. The
question is whether the surrogate in Eq.~\eqref{eq:major} avoids recomputing the exact friction
Hessian at every nonlinear iteration without changing its first-order accuracy.
Fig.~\ref{fig:friction}(a) uses a box on a $20^\circ$ incline with $h=2\,\mathrm{ms}$ and sweeps
$\mu=0.1$--$0.85$. The baseline recomputes the exact friction Hessian at every Newton iteration,
whereas the proposed model forms a constant surrogate Hessian once per time step. The companion
refinement test in Fig.~\ref{fig:friction}(b) uses the same incline with $\mu=0.6$, initializes the
box downhill at $v_0=3\,\mathrm{m/s}$, and varies $h$ from $20$ to $0.625\,\mathrm{ms}$.

Once $\mu$ enters the sticking regime, the exact model with per-iteration Hessian updates requires
16--60 Newton iterations per step, while ours remains at 3--4; at $\mu=0.5$, the counts are 18 and
3, respectively. Under time-step refinement, the slide-distance gap decreases from $148.02$ to
$4.81\,\mathrm{mm}$. A log--log fit against $1/h$ gives a slope of $-0.99$, confirming the predicted
$O(h)$ gap. The insets in Fig.~\ref{fig:friction}(b) visualize this convergence: the two models'
downhill stopping positions become increasingly aligned as $h$ decreases. Thus the quadratic
surrogate removes the friction-dependent Newton cost without reducing temporal order.

\subsection{Throughput}

In this section, we compare the throughput of our method against several widely used physics simulators. We use
the same four-hinge cardboard box in a $43^\circ$ tilted drop with $h=3\,\mathrm{ms}$. Every method
receives the same 24-vertex, 18-triangle surface mesh while retaining its native contact
representation. The comparison includes our GPU batch and single-thread CPU implementations,
MJWarp~\cite{mujocowarp2025}, MuJoCo~\cite{todorov2012mujoco}, Drake hydroelastic
contact~\cite{elandt2019pressure}, and Genesis's built-in StiffGIPC solver~\cite{huang2025stiffgipc}.
GPU methods batch independent
worlds; CPU curves use one single-thread process per world, up to the 24 physical cores. Throughput
is measured in environment steps per second over 240 time steps.

Fig.~\ref{fig:throughput}(a) shows how throughput scales with the number of parallel environments.
Our GPU implementation achieves $99.5$k environment steps per second with 256 environments and
$1.46$M with 65,536 environments. The CPU implementation reaches $572$k environment steps per
second with 24 processes, which the GPU implementation surpasses at 2,048 environments.

The best-throughput comparison in Fig.~\ref{fig:throughput}(b) exposes the speed--fidelity tradeoff.
MJWarp and MuJoCo reach $27.35$M and $3.64$M environment steps per second, respectively, but both
penetrate the plane by $12.5\,\mathrm{mm}$; Drake reaches $87.3$k with $1.69\,\mathrm{mm}$ of
penetration. Our GPU and CPU paths reach $1.46$M and $572$k while maintaining a minimum signed
distance of $+1.56\,\mathrm{mm}$. In this scene, Genesis/StiffGIPC remains penetration-free but
reaches only $3.6$k environment steps per second with 64 instances.

\subsection{Manipulation}

{\color{black}
We aim to reproduce real-world contact-rich manipulation in simulation through real-to-sim replay,
using plate stacking and sweeping pens into a cabinet as test tasks.
For each task, we record the Franka arm's joint positions during real execution
and replay the same trajectory in our simulator and MuJoCo. The accompanying video compares both
simulations with the real execution from external and wrist-mounted camera views.

\textit{Plate stacking.} The Franka arm stacks three initially separated plates
(Fig.~\ref{fig:plate-stacking}(a)), whose very thin walls and concave interiors produce multiple
plate--plate and gripper--plate contacts. Both simulators track the same recorded joint-position
trajectory using PD control with a time step of $h=2\,\mathrm{ms}$. Replaying the full
$23.7\,\mathrm{s}$ trajectory takes $1.56\,\mathrm{s}$ of wall-clock time in MuJoCo(CPU)
and approximately $9.36\,\mathrm{s}$ in ours(CPU), corresponding to approximately $2.53\times$
real-time speed for our method.
Our Warp implementation achieves an aggregate throughput of $89.4$k environment steps per second
on the same trajectory with $2{,}048$ parallel environments.

Both simulators successfully stack two plates (Fig.~\ref{fig:plate-stacking}(b)). The plates
interpenetrate in MuJoCo during the final three-plate stacking stage, disrupting the stack
(Fig.~\ref{fig:plate-stacking}(c)--(e)), although MuJoCo runs approximately $6\times$ faster than our method.
Our method remains penetration-free
and reproduces the three-plate stack observed in the real execution. The wrist-camera insets
show the relative arrangement of the plate rims.

\textit{Sweeping pens into a cabinet.} Starting from the setup in Fig.~\ref{fig:sweeping-pens}(a),
the arm sweeps pens from the cabinet top into an open drawer and then pushes the drawer closed.
The cabinet is modeled as an articulated body with a prismatic joint connecting the drawer to
the cabinet frame. The task couples drawer motion with contacts among the slender pens and
between the pens and the drawer. Replaying the full $36.1\,\mathrm{s}$ trajectory
with a time step of $h=2\,\mathrm{ms}$ takes $2.68\,\mathrm{s}$ of wall-clock time in MuJoCo
(CPU) and approximately $18.8\,\mathrm{s}$ in ours (CPU), corresponding to
approximately $1.92\times$ real-time speed for our method. Our Warp implementation achieves
$70$k environment steps per second with
$2{,}048$ parallel environments.

Both simulators complete the task, with the pens falling into the drawer as in the real execution.
The difference appears as the pens settle into a pile:
MuJoCo exhibits visible jitter in the accumulated pens despite running approximately $7\times$
faster than our method, whereas ours settles without oscillation.
The axial rotation of one tracked pen in Fig.~\ref{fig:sweeping-pens}(d) illustrates this
difference: MuJoCo shows repeated angular fluctuations, while ours exhibits no jitter.
This comparison tests the stability of complex, sustained contacts among densely packed,
slender pens after successful placement.
}

\section{CONCLUSIONS}

{\color{black}
We presented an efficient simulation method for contact-rich articulated manipulation that
inherits IPC's intersection-free guarantee. By exploiting the structure of affine body dynamics,
our minimal-coordinate preconditioner accelerates the linear solve, while a per-step quadratic
friction majorizer reduces nonlinear solve cost. The analysis and experiments demonstrate improved
solver convergence in the near-rigid regime, real-time performance, and efficient batched
simulation. Comparisons with commonly used simulation methods show that our approach preserves
contact stability in challenging manipulation scenarios involving articulated mechanisms and
thin geometry. The real-to-sim results further demonstrate its ability to reproduce physical
interactions that are difficult to capture reliably with existing real-time simulators.

The method has limitations that motivate further work. The friction approximation is first order
in the time step, and its practical accuracy requires further assessment across a broader range
of robotic interactions. Our current real-to-sim evaluation focuses on recorded trajectory replay.
Extending this evaluation to longer-horizon tasks and closed-loop control will help establish the
method's utility in more general robotic settings. We also plan to investigate batched simulation
for contact-rich policy learning and validation.
}

\bibliographystyle{IEEEtran}
\bibliography{references}

\end{document}